\documentclass[10pt,twocolumn,letterpaper]{article}

\usepackage[pagenumbers]{cvpr} % To force page numbers, e.g. for an arXiv version

\usepackage{needspace}

\definecolor{cvprblue}{rgb}{0.21,0.49,0.74}
\usepackage[breaklinks,colorlinks,allcolors=cvprblue]{hyperref}
\usepackage{xcolor}
\definecolor{deepPink}{HTML}{C2185B}
\def\confName{CVPR}
\def\confYear{2027}

\title{EvoSight: Learning from Self-Verification for Evolving Visual Agents}
\author{%
    Changsong Wen\textsuperscript{1,}\thanks{These authors contributed equally.}\quad
    Kele Shao\textsuperscript{2,}\footnotemark[1]\quad
    Yannian Gu\textsuperscript{1,}\footnotemark[1]\quad
    Zelin Peng\textsuperscript{3,}\thanks{Project leader: Zelin Peng.\enspace\textsuperscript{\textdaggerdbl}Corresponding author: Wei Shen.}\\
    Guoli Jia\textsuperscript{4}\quad
    Yu Huang\textsuperscript{1}\quad
    Wei Shen\textsuperscript{1,}\footnotemark[3]\\[4pt]
    \textsuperscript{1}Shanghai Jiao Tong University\quad
    \textsuperscript{2}Zhejiang University\\
    \textsuperscript{3}JD.com\quad
    \textsuperscript{4}Tsinghua University
}
\hypersetup{%
    pdftitle={EvoSight: Learning from Self-Verification for Evolving Visual Agents},
    pdfauthor={Changsong Wen, Kele Shao, Yannian Gu, Zelin Peng, Guoli Jia, Yu Huang, Wei Shen}
}

\begin{document}
\maketitle
\begin{abstract}
%Visual agents use code execution to extract precise numerical evidence from images, interleaving visual observations, language-based reasoning, and tool feedback to solve complex visual problems.
%
Visual agents use tools to inspect images and perform numerical computations, incorporating the resulting evidence into multi-step reasoning.
However, incorrect visual premises can still produce precise, internally consistent computational results, allowing perceptual errors to propagate through subsequent reasoning.
To address this problem, we propose EvoSight, a self-evolving visual agent equipped with a self-verification harness to detect and correct such errors.
The harness coordinates parallel checks by EvoSight to independently verify visual facts and assess whether conclusions are supported by tool outputs, integrating the findings into feedback to guide the model's subsequent reasoning.
We further develop an autonomous training framework in which EvoSight analyzes harness feedback from successful corrections to identify its weaknesses and derive learning preferences.
It then selects teacher trajectories aligned with these preferences and uses them to update its parameters.
By combining self-verification with harness-guided training, EvoSight-35B-A3B improves average accuracy over the SFT baseline by 4.9\% across four visual reasoning benchmarks.
On the challenging BabyVision benchmark, EvoSight achieves a 5.7\% accuracy gain even without test-time self-verification, supporting the effectiveness of training with harness feedback.
% 视觉智能体借助多轮代码调用，将视觉观察、语言推理与工具反馈交织为多模态思维链，逐步将感知信息转化为精确的数值证据，从而支撑复杂视觉问题的求解。
% %
% 然而，多步视觉推理依赖一系列相互衔接的感知与判断，即使整体解题思路正确，某个关键步骤的局部差错也可能导致最终答案错误。
% %
% 为此，我们提出一种由自核验 harness 引导的能力内化框架，使视觉智能体能够利用自身纠错经历实现能力的自演进。
% %
% 首先，我们构建自核验 harness，由同一模型承担判定、感知和证据三种专家。
% %
% 判定专家识别关键疑点并分派核验任务：感知专家独立查证视觉事实，证据专家审查推断是否得到实际证据支持；随后，判定专家综合核验结果，并向模型提供针对性的纠错反馈。
% %
% 自核验能够帮助纠正局部失误，但其反馈还需通过后续学习转化为模型自身的能力提升。
% %
% 随后，模型结合核验反馈与修正轨迹，识别自身能力短板，并将有效的纠错行为提炼为明确的学习目标。模型依据这些目标评价教师轨迹中的相关行为，构建针对性的训练数据，并通过后续参数更新内化相关能力，形成由自身纠错经验驱动的自我改进闭环。
\end{abstract}    
\begin{figure}[t]
	\centering \includegraphics[width=0.96\linewidth]{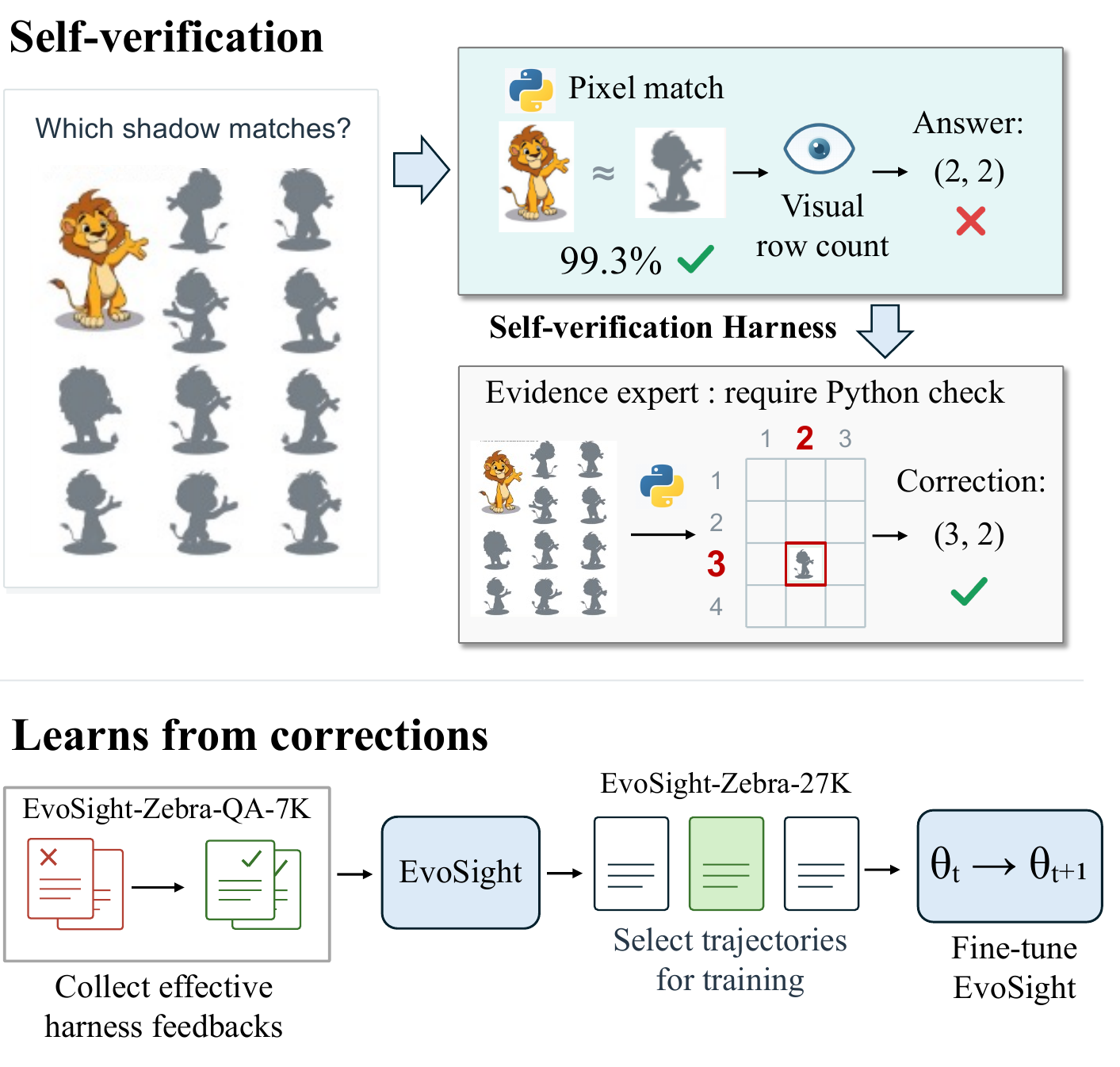}
\caption{\textbf{Overview of EvoSight.} The self-verification harness diagnoses visual error, and EvoSight fixes it (top). The model uses corrective verification feedback to summarize learning preferences and select teacher trajectories for further fine-tuning (bottom).}
\label{intro_fig}
\end{figure}

\section{Introduction}
Visual agents combine perception with iterative tool use to solve complex visual problems that require precise perception and multi-step reasoning.
Recent approaches incorporate visual tools into reasoning, ranging from predefined image operations~\cite{zheng2026deepeyes,vtoolr12025,lai2026minio} to dynamically generated Python code for image processing and numerical computation~\cite{zhao2025pyvision,zhang2026thyme,hong2026deepeyesv,Guo_2026_CVPR}.
The resulting images and numerical outputs serve as new evidence for subsequent reasoning.
%Tool-augmented visual reasoning is becoming an important capability for frontier multimodal large language models (MLLMs).
%
Recent frontier multimodal large language models (MLLMs), including DeepSeek-V4.1-Flash~\cite{deepseekai2026deepseekv41flash} and Kimi K3~\cite{kimiteam2026kimik3}, also emphasize the development of tool-assisted visual reasoning capabilities, with evaluations on benchmarks such as BabyVision~\cite{chen2026babyvision} and ZeroBench~\cite{roberts2025zerobench}.

Effective agent execution depends on reliable feedback from the environment. 
In coding tasks, for example, runtime errors can provide immediate, explicit failure feedback on the execution environment.
However, when visual perception is involved in reasoning, agents may misinterpret key visual facts without triggering execution errors.
Tool execution can produce precise numerical results while leaving other critical visual facts unverified.
Precise numerical feedback can further mislead the agent.
The resulting reasoning may remain internally consistent yet lead to incorrect conclusions.
As illustrated in Figure~\ref{intro_fig}, a pixel overlap of 99.3\% confirms the shadow match, but the agent still reports an incorrect row index based on visual counting at a critical step.
Detecting and correcting such errors requires independently verifying key visual facts and checking whether conclusions are supported by reliable observations and code execution results.

To this end, we introduce EvoSight, a visual agent equipped with a self-verification harness that coordinates three complementary expert roles to verify visual facts and assess whether conclusions are supported by evidence, guiding the agent to re-examine specific reasoning steps.
Given an initial solution trajectory, the same model assumes three complementary roles. 
A decision expert examines the initial trajectory to identify visual facts and reasoning claims that require verification, then assigns focused questions to the perception and evidence experts.
A perception expert re-examines relevant visual facts in a new context containing a focused question and the relevant images, without access to the initial reasoning trace.
An evidence expert examines the reasoning relevant to its assigned verification question, checking whether EvoSight treats untested assumptions as facts or draws conclusions beyond what the execution results support.
The decision expert integrates these findings into verification feedback, guiding EvoSight to gather additional evidence or re-examine specific steps in its reasoning.
\begin{figure}[t]
	\centering \includegraphics[width=0.9\linewidth]{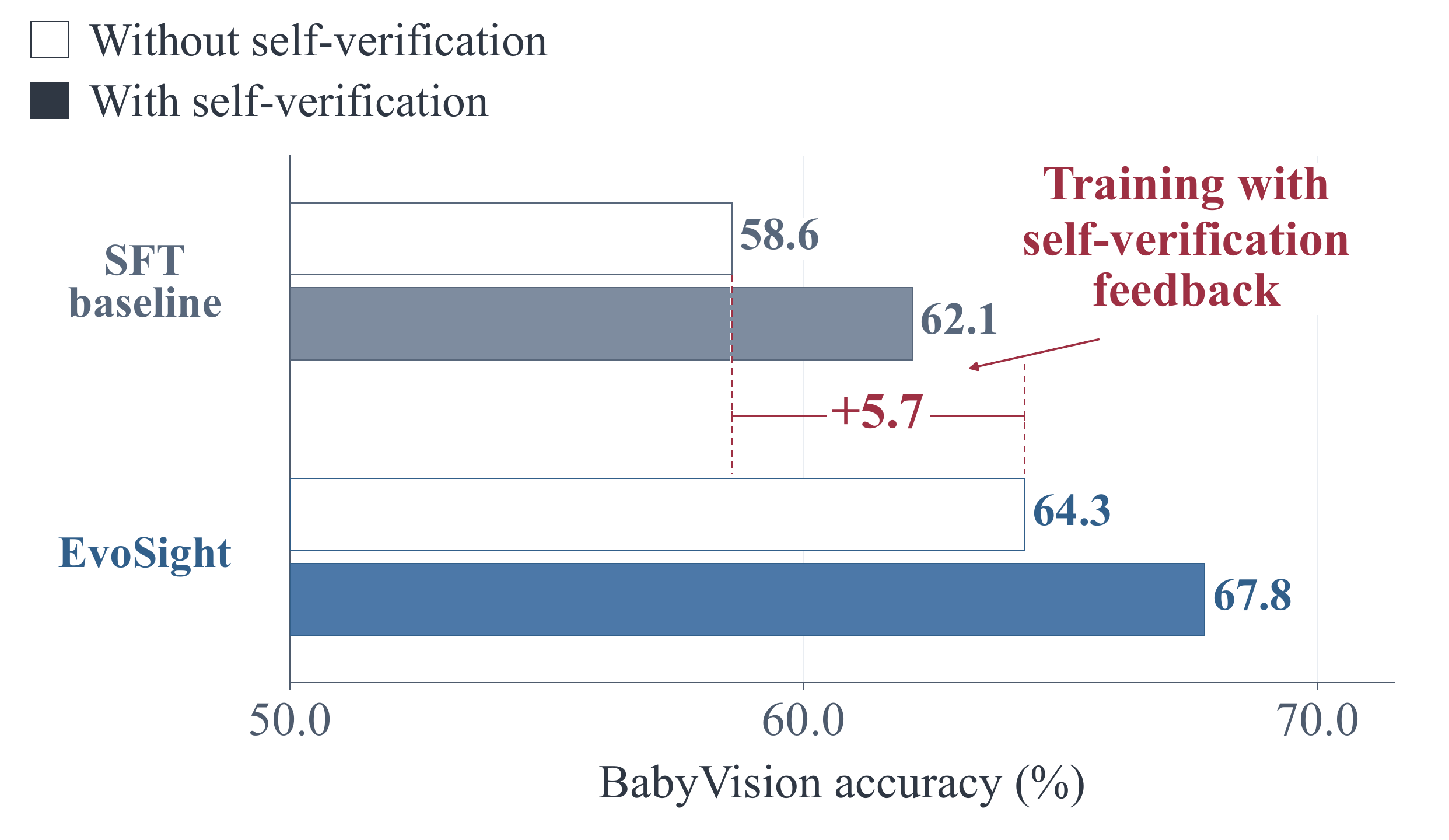}
\caption{Without test-time self-verification, EvoSight achieves 64.3\% accuracy on BabyVision, compared with 58.6\% for the SFT baseline. Enabling the harness on the trained model brings accuracy to 67.8\%.}
\label{intro_fig2}
\end{figure}

We develop an autonomous training framework that extends the role of self-verification from checking individual solutions to guiding the model’s own learning.
The model analyzes expert reports and verification feedback that lead to successful corrections, using its initial and revised trajectories as context to identify its weaknesses.
It summarizes these findings as explicit learning preferences.
The model then acts as a judge of available teacher trajectories, assessing their relevance to these learning preferences to select data for subsequent fine-tuning.
Fine-tuning on the selected examples directs parameter updates toward the identified weaknesses.

To support this training framework, we construct EvoSight-Zebra-27K, a collection of 27K tool-use trajectories generated by Kimi K3 on visual tasks from Zebra-CoT~\cite{li2026zebracot}.
The same trajectory set supports both cold-start supervised fine-tuning and subsequent preference-guided selection for continued training.
We also use EvoSight-Zebra-QA-7K, a subset of 7K visual question-answer pairs from the same source, to collect successful self-verification corrections and derive learning preferences.

We evaluate EvoSight-35B-A3B on BabyVision, PerceptionBench, MathVision-mini, and ZeroBench.
EvoSight improves average accuracy over the SFT baseline by 4.9\%, with a 9.2\% gain on BabyVision.
Improvements over the SFT baseline without test-time self-verification (Figure~\ref{intro_fig2}) further suggest that EvoSight benefits from training guided by the harness.

\label{sec:intro}

\section{Related Work}
\label{sec:related_work}

\begin{figure*}[t]
	\centering \includegraphics[width=0.96\linewidth]{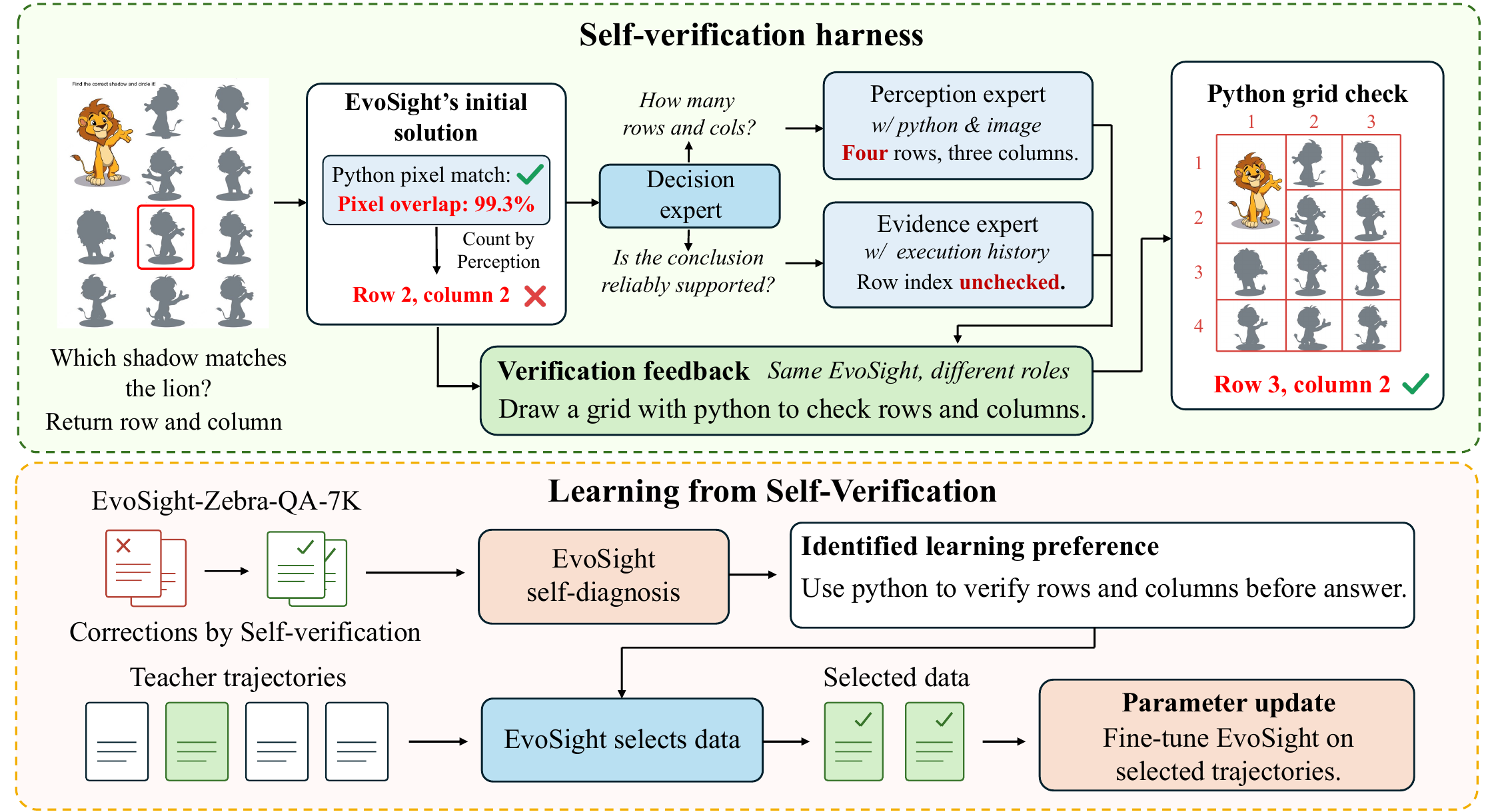}
\caption{\textbf{Overview of EvoSight.}
\textbf{Top:} The same EvoSight model performs self-verification through decision, perception, and evidence roles.
\textbf{Bottom:} EvoSight derives learning preferences from successful corrections and selects aligned teacher trajectories for continued fine-tuning.}
\label{pipeline_fig}
\end{figure*}

\subsection{Visual Agents and Verification}

\paragraph{Tool-Assisted Visual Reasoning.}
Multimodal models establish visual understanding and instruction-following capabilities through vision-language alignment and instruction tuning~\cite{li2023blip2,liu2023llava}.
Tool-assisted approaches extend this setting by allowing models to manipulate images and execute computations during inference.
DeepEyes~\cite{zheng2026deepeyes} and VTool-R1~\cite{vtoolr12025} learn policies for image operations, enabling inspection of visual details beyond the initial input.
Moving beyond dedicated image operations, Thyme~\cite{zhang2026thyme} and CodeVision~\cite{Guo_2026_CVPR} generate executable code for visual processing and numerical computation.
However, interpreting the resulting tool outputs can still introduce errors into subsequent reasoning~\cite{rtwi2026}.

\paragraph{Verification and Feedback.}
CodeV~\cite{codev2026} introduces tool-aware policy optimization with step-wise rewards defined on visual tool inputs and outputs.
Reliable Thinking with Images~\cite{rtwi2026} studies the reliability of visual cue extraction and reasoning, while VQS~\cite{vqs2026} combines program verification with visual fact-checking.
For model training, Agent0-VL~\cite{agent0vl2025} develops a self-rewarding reinforcement-learning framework for tool-integrated vision-language reasoning.
ReVuE~\cite{revue2026} uses reflection-conditioned teacher predictions to reweight token-level on-policy distillation losses.
These methods explore process-level rewards, self-rewarding optimization, and teacher-guided distillation for improving visual reasoning.

\subsection{Recursive Self-Improvement}

\paragraph{Evolving Harnesses and Memory.}
Harness optimization improves agents by modifying the components that organize their execution.
The Darwin G\"odel Machine~\cite{zhang2025dgm} edits agent code and retains empirically validated changes, while GEPA~\cite{gepa2026} uses reflection on execution traces to evolve prompts.
To structure harness updates, ModularRSI~\cite{modularrsi2026} evolves functional modules separately before integrating them, and HarnessPro~\cite{harnesspro2026} selects candidate harnesses according to performance--cost trade-offs.
Memory-based approaches instead retain experience for later use: ACE~\cite{zhang2025ace} maintains strategy playbooks, ReasoningBank~\cite{ouyang2025reasoningbank} stores reasoning memories, and ViLoMem~\cite{vilomem2026} maintains visual and logical experiences in multimodal memory.
These approaches retain improvements in executable components and reusable context, without directly updating the underlying model parameters.

\paragraph{Learning from Experience.}
Self-training methods use generated reasoning and interaction experience as supervision for model updates.
STaR~\cite{zelikman2022star} iteratively fine-tunes on rationales that yield correct answers.
RISE~\cite{qu2024rise} trains on multi-turn revision trajectories, while SCoRe~\cite{kumar2024score} uses reinforcement learning to improve self-correction.
SEED~\cite{seed2026} extracts hindsight skills from completed trajectories and combines their token-level distillation signals with outcome-based reinforcement learning.
Alongside constructing supervision, curriculum methods determine which tasks to emphasize.
Skill-Aware Data Selection~\cite{skillaware2026} prioritizes examples targeting weaker student skills and encourages explicit skill decomposition during fine-tuning.
Marvo~\cite{marvo2026} trains a challenger to generate questions using the solver's performance difference with and without tools as a reward, producing an adaptive curriculum for tool use.
These approaches emphasize training directly on generated reasoning or revision trajectories, distilling extracted skills, and shaping curricula through skill assessment or question generation.
EvoSight instead selects teacher trajectories targeting its own diagnosed weaknesses, guided by learning preferences derived from successful self-verification corrections.

\section{Method}
\label{sec:method}
We introduce EvoSight as a framework for harness-guided self-improvement of visual agents, as illustrated in Figure~\ref{pipeline_fig}.
The central idea is to use self-verification to identify what the model should learn from its corrections.
This connects verification feedback with parameter updates through preference-guided trajectory selection.

\subsection{Preliminaries}
\label{sec:method_initialization}
EvoSight interleaves reasoning with Python tool use to solve visual reasoning tasks.
For a task $x$, EvoSight receives an image and a question.
It uses a stateful Python sandbox to process visual inputs and perform numerical computations, and incorporates the resulting observations into its reasoning.
The resulting trajectory $\tau(x)$ contains reasoning steps, tool calls, observations, and a final answer.
To establish these initial capabilities, we collect EvoSight-Zebra-27K, a collection of 27K tool-use trajectories generated by Kimi K3 from Zebra-CoT question-answer pairs~\cite{li2026zebracot}.
Details of dataset construction and trajectory statistics are provided in Sec.~\ref{sec:data_preparation}.
We perform one epoch of supervised fine-tuning on these 27K teacher trajectories and use the resulting intermediate checkpoint as the cold-start EvoSight model.
At this stage, EvoSight has acquired initial tool-use capabilities.
The self-verification harness examines $\tau(x)$ and provides verification feedback when further checks are needed.
After this cold-start stage, EvoSight uses self-verification feedback to derive learning preferences and select teacher trajectories for continued fine-tuning.

\subsection{Self-Verification Harness}
\label{sec:method_verification}
The self-verification harness coordinates three roles within
\textbf{the same EvoSight model} to check task-relevant visual facts
and assess whether the inferences in its initial trajectory
are supported by evidence.
Each role uses a different prompt and context.
Perception checks establish what is visible in the supplied images,
while evidence checks assess what the recorded observations support.
The decision expert reconciles these findings and directs further checks
when they conflict or leave a critical claim unresolved.

\paragraph{Decision Expert.}
The decision expert first examines EvoSight's initial solution trajectory to identify specific visual facts and reasoning claims that require verification.
It directs the perception expert to re-examine specific visual facts and the evidence expert to assess whether the assumptions and inferences in the trajectory are supported by reliable tool outputs.
It compares the expert reports with the corresponding claims in the initial trajectory and requests additional expert checks if needed.
It then decides whether EvoSight should re-examine its solution.
If so, it provides verification feedback identifying the visual facts or reasoning steps to re-examine.
The feedback is appended to the existing trajectory, and EvoSight continues from this context to perform additional checks and refine its solution.

\paragraph{Perception Expert.}
The perception expert receives a focused verification question and the relevant images in a new context, without access to EvoSight's initial reasoning trace.
It uses Python in a separate notebook to inspect the images and returns a report of its observations on the requested visual facts.
The report provides a separate visual assessment that the decision expert can compare with the corresponding claims in the initial solution.
For example, in Figure~\ref{pipeline_fig}, the perception expert counts four rows and three columns, contradicting the initial description of the image layout.
Excluding the initial reasoning trace reduces the influence of EvoSight's prior interpretation on these visual checks.

\begin{figure*}[t]
	\centering \includegraphics[width=0.75\linewidth]{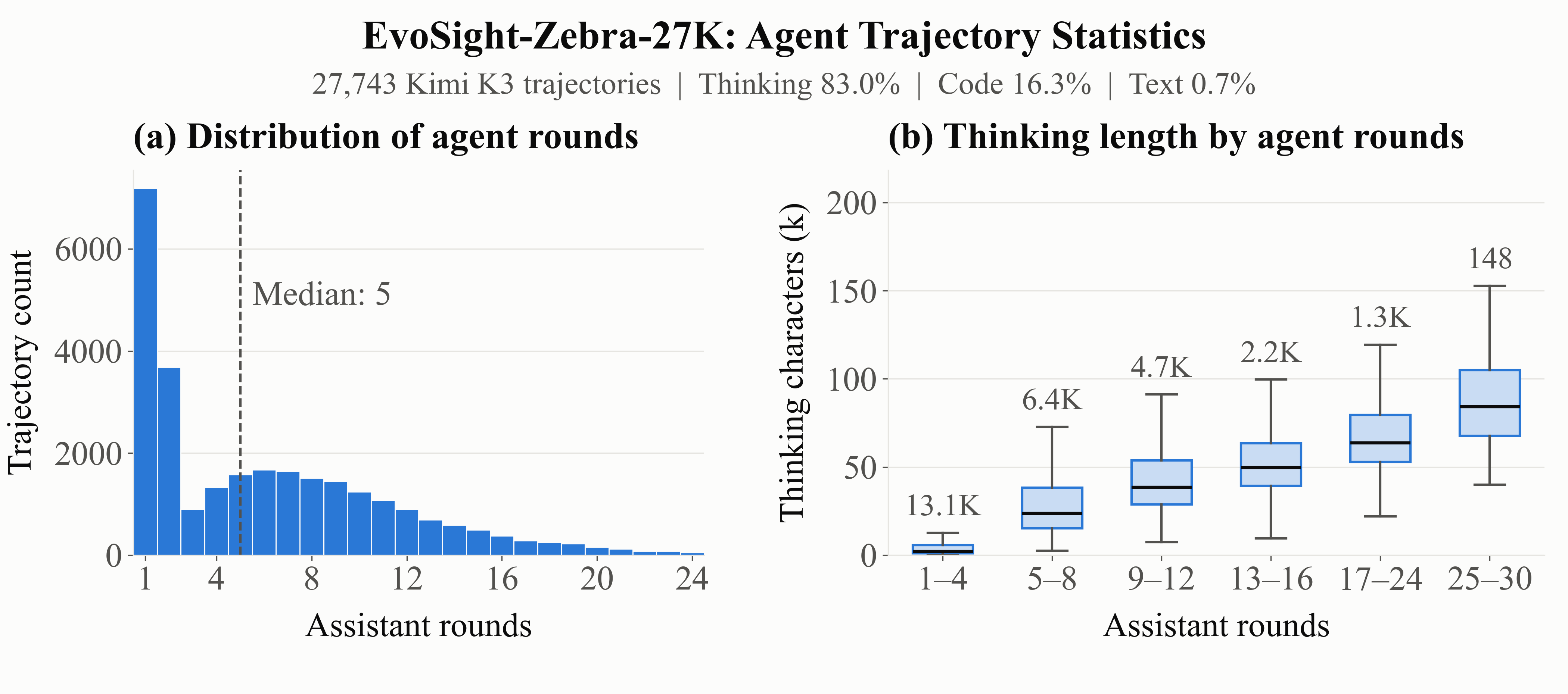}
    \caption{\textbf{Statistics of the 27,743 Kimi K3 training trajectories.}
(a) Distribution of assistant rounds, with a median of 5.
(b) Thinking length in thousands of characters, grouped by assistant rounds. Numbers above each group indicate trajectory counts.}
    \label{fig:trajectory_stats}
\end{figure*}

\paragraph{Evidence Expert.}
The evidence expert receives a specific verification question from the decision expert, with access to EvoSight's full initial trajectory for context.
The evidence expert reviews the reasoning steps, tool calls, and observations relevant to the assigned question.
Its report tells the decision expert which claims the recorded evidence does not support and what further checks are needed.
For example, in Figure~\ref{pipeline_fig}, the evidence expert notes that the reported row index is not supported by the recorded tool outputs.

Let $\theta$ denote EvoSight's parameters and $\mathcal{H}_{\theta}$ its self-verification harness.
When verification feedback is provided, EvoSight uses it to gather additional evidence or revise its reasoning:
\begin{equation}
\begin{aligned}
F(x) &= \mathcal{H}_{\theta}(x,\tau(x)),\\
\widetilde{\tau}(x)
&\sim p_{\theta}(\cdot \mid x,\tau(x),F(x)).
\end{aligned}
\label{eq:self_verification}
\end{equation}
The experts and the revision process share the same parameters $\theta$, which remain fixed during inference with the self-verification harness.
The initial trajectory, verification feedback, and revised trajectory together provide the records used for subsequent learning preference derivation.

\subsection{Learning from Self-Verification}
\label{sec:method_selection}
EvoSight guides its own training by deriving learning preferences from successful self-verification corrections and using them to select teacher trajectories for fine-tuning.
\paragraph{Learning Preference Derivation.}
We use EvoSight-Zebra-QA-7K, a subset of 7K visual question-answer pairs from the same source, to collect corrections from the self-verification harness.
Starting from the cold-start checkpoint, EvoSight generates initial trajectories for these questions and performs self-verification.
We retain cases in which its initial answer is incorrect, and its revised answer after verification feedback is correct.
For each case, EvoSight compares its initial and revised trajectories, using the expert reports and verification feedback to identify the cause of failure and what contributed to the successful correction.
It produces one case-level learning preference specifying what it should learn to address similar errors.

For example, the case in Figure~\ref{pipeline_fig} yields a preference for verifying row and column indices with Python before answering.
This preference describes a reusable checking behavior rather than the answer to the current question.
These feedbacks provide concrete evidence of how the reasoning changed and help the model identify behaviors worth learning beyond the corrected task.

We encode these case-level learning preferences as text embeddings and group them using average-linkage agglomerative clustering with cosine distance.
The same EvoSight model summarizes the preferences within each cluster into one category-level learning preference, forming the set $L$ used to assess candidate teacher trajectories.

\paragraph{Trajectory Selection and Fine-Tuning.}
EvoSight acts as an LLM judge to classify individual reasoning steps and tool calls in the teacher trajectories $\mathcal{D}$.
For each step, it determines which category-level learning preference in $L$ best matches the step.
It outputs a single preference label, or an unrelated label if the step matches none of the preferences.

For each trajectory $\tau$, we compute the relevance ratio $r(\tau)$ of steps assigned to any of the learning preferences.
We identify the two preferences with the most assigned steps and denote their step counts by $n_{(l_1)}(\tau)$ and $n_{(l_2)}(\tau)$.
The trajectory score is defined as:
\begin{equation}
s(\tau)=r(\tau)
\left[n_{(l_1)}(\tau)+n_{(l_2)}(\tau)\right].
\label{eq:trajectory_selection_score}
\end{equation}
The relevance ratio favors trajectories with less unrelated content, reducing dilution of supervision for the identified learning needs.
However, this ratio does not account for how the relevant steps are distributed across learning preferences.
The sum of the two largest counts rewards more steps devoted to the main learning preferences, favoring trajectories that provide substantial supervision for a focused set of needs.

We select the top-ranked fraction $\rho$ of trajectories according to $s(\tau)$ to form $\mathcal{D}_{\mathrm{s}}$ and continue supervised fine-tuning of the same EvoSight model on this subset by minimizing
\begin{equation}
\mathcal{L}_{\mathrm{SFT}}(\theta)
=
-\sum_{(x,\tau)\in\mathcal{D}_{\mathrm{s}}}
\log p_{\theta}(\tau\mid x).
\label{eq:preference_guided_training}
\end{equation}
Here, the trajectory likelihood is evaluated only on the generated tokens, with tool outputs used as context.
Correction feedback supplies diagnostic signals, while the selected K3 trajectories provide training supervision.
These parameter updates allow EvoSight to learn from self-verification by training on trajectories aligned with its learning preferences.

\section{Statistics of EvoSight-Zebra-27K}
\label{sec:data_preparation}
Zebra-CoT~\cite{li2026zebracot} provides complex visual reasoning tasks with spatial, symbolic, and algorithmic reasoning, making it suitable for training visual agents to solve problems with tools.
The selected tasks cover categories including visual search, multi-hop object counting, jigsaw puzzles, geometric and graph reasoning.
We use Kimi K3 to generate tool-use trajectories with the SWE-Vision harness~\cite{unipat2026swevision}, which provides a stateful Python environment for iterative image processing and numerical computation.
We retain only trajectories with correct final answers, without additional filtering of their reasoning or tool use.
The resulting \textbf{EvoSight-Zebra-27K} comprises 27,743 teacher trajectories for cold-start supervised fine-tuning and subsequent preference-guided selection.
As shown in Figure~\ref{fig:trajectory_stats}, the trajectories involve iterative tool use, with a median of five assistant rounds.
Thinking length, measured in characters, generally increases with the number of rounds.

% Queue the main results table for the start of the experiments.
\begin{table*}[t]
    \centering
    \caption{\textbf{Comparison on visual reasoning and perception benchmarks on accuracy.}
    Avg. is the mean accuracy over all four benchmarks.
    All PerceptionBench$^{*}$ results use the same 300 questions,
    sampled uniformly across its subtypes.}
    \label{tab:main_results}

    \small
    \setlength{\tabcolsep}{5.5pt}
    \renewcommand{\arraystretch}{1.13}

    \begin{tabularx}{\textwidth}{
        @{}
        >{\raggedright\arraybackslash}X
        cccc
        >{\centering\arraybackslash}p{3.5em}
        @{\hspace{2pt}}
    }
        \toprule
        \textbf{Method} &
        \textbf{BabyVision} &
        \textbf{PerceptionBench}$^{*}$ &
        \textbf{MathVision-mini} &
        \textbf{ZeroBench} &
        \textbf{Avg.} \\
        \midrule

        \rowcolor{black!4}
        \multicolumn{6}{l}{\textit{Visual reasoning without tools}} \\
        Qwen3.6-35B-A3B~\cite{qwen2026qwen36}
            & 28.6 & 45.3 & 73.7 & 7.0 & 38.7 \\
        Qwen3.6-27B~\cite{qwen2026qwen36}
            & 33.2 & 41.7 & 75.7 & 7.0 & 39.4 \\
        Gemma 4-31B~\cite{gemmateam2026gemma4}
            & 25.5 & 36.0 & 72.7 & 2.0 & 34.1 \\
        InternVL3.5-38B~\cite{opengvlab2025internvl35}
            & 17.5 & 30.7 & 59.2 & 1.0 & 27.1 \\
        ZwZ2 (Qwen3.6-27B)~\cite{wei2026zoomingv2}
            & 28.4 & 37.7 & 70.1 & 2.0 & 34.6 \\
        HopChain (Qwen3.5-397B-A17B)~\cite{wang2026hopchain}
            & 32.2 & -- & -- & 8.0 & -- \\
        \midrule

        \rowcolor{black!4}
        \multicolumn{6}{l}{\textit{Tool-augmented visual reasoning (Python)}} \\
        Beacon-8B~\cite{wang2026beacon}
            & 18.0 & -- & -- & -- & -- \\
        ZwZ2 (Qwen3.6-27B)~\cite{wei2026zoomingv2}
            & 50.0 & 56.0 & 76.0 & 13.0 & 48.8 \\
        Qwen3.6-35B-A3B~\cite{qwen2026qwen36}
            & 43.0 & 50.7 & 73.7 & 7.0 & 43.6 \\
        Qwen3.6-27B~\cite{qwen2026qwen36}
            & 49.7 & 51.7 & 81.2 & 9.0 & 47.9 \\
        Gemma 4-31B~\cite{gemmateam2026gemma4}
            & 31.7 & 48.7 & 72.4 & 6.0 & 39.7 \\
        \midrule

        \rowcolor{black!4}
        \multicolumn{6}{l}{\textit{Our framework (Qwen3.6-35B-A3B, with Python)}} \\
        \textcolor{black!60}{\textit{Qwen3.6-35B-A3B SFT}}
            & \textcolor{black!60}{58.59}
            & \textcolor{black!60}{57.00}
            & \textcolor{black!60}{86.62}
            & \textcolor{black!60}{15.0}
            & \textcolor{black!60}{54.3} \\

        \rowcolor{tableblue!8}
        \rule[-3.5pt]{0pt}{6pt}\quad
        \textbf{EvoSight}
            & \textbf{67.78}
            & \textbf{62.89}
            & \textbf{89.25}
            & \textbf{17.0}
            & \textbf{59.2} \\
        \bottomrule
    \end{tabularx}

    \par\vspace{6pt}
\end{table*}

We also select a subset consisting of 7K question-answer pairs to form \textbf{EvoSight-Zebra-QA-7K}.
We retain only the images, questions, and reference answers from Zebra-CoT.
For these questions, the cold-start EvoSight model generates its own trajectories and performs self-verification.
Successful corrections are used to derive learning preferences, which guide selection from EvoSight-Zebra-27K for continued fine-tuning.
%
% After each update, EvoSight generates new correction experiences, derives new preferences, and selects trajectories again from the same pool.
% Previously selected trajectories remain eligible for later iterations.
% The embedding model, clustering procedure, and scoring rule remain fixed, while the updated EvoSight parameters govern diagnosis, preference summarization, and step assignment.
% The model thus determines the supervision for its subsequent updates through a recursive improvement loop.
%
% 实现细节（保留供附录使用）：每条非空 assistant text 和每个 tool_call 分别为一个 step。
% 每次至多标12步但提供完整轨迹；全池标注合法后才选数，同分以固定 sample-ID hash 打破。
% 不裁掉无关步骤，也不依据行为标签额外加权 token；仅更新语言模型，冻结视觉编码器和 projector。
% embedding 模型、聚类规则和分数公式跨轮固定，反思、行为概括和步骤分类使用当轮 Solver。

% TODO [Quality criterion]: Intro 的 quality and relevance 中，relevance 已由上述行为评分落实。
% 当前证据未确认独立的轨迹质量评分器；若论文需要独立质量维度，应补充实际判据，不能将行为相关性分数写成正确性分数。
% TODO [Reported iteration budget]: 补充论文所报告递归实验的实际轮数/训练预算；不将固定选集重复训练的阶段数视为动态诊断与选数轮数。

\section{Experiments}
\subsection{Implementation Details}
We adopt Qwen3.6-35B-A3B~\cite{qwen2026qwen36} as the vision-language backbone. 
The cold-start checkpoint is obtained through one epoch of supervised fine-tuning on 27K Kimi K3~\cite{moonshot2026kimik3} tool-use trajectories collected using the SWE-Vision harness~\cite{unipat2026swevision} on Zebra-CoT~\cite{li2026zebracot}. 
During fine-tuning, we update the language-model parameters while keeping the vision encoder and multimodal projector frozen.
Training uses 16 NVIDIA H200 GPUs, a global batch size of 32 packed sequences, and a maximum sequence length of 131,072 tokens. We optimize with AdamW~\cite{loshchilov2019adamw}, using a learning rate of $4\times10^{-6}$, weight decay of 0.01, and a cosine learning-rate schedule with 2\% warmup.

We apply the self-verification harness to EvoSight-Zebra-QA-7K to derive learning preferences from successful corrections.
We use Qwen3-Embedding-0.6B~\cite{qwen3embedding} to embed the case-level preferences and cluster them into 16 groups, each summarized by EvoSight into one category-level learning preference.
The current EvoSight assesses the teacher trajectories against these preferences and selects the top 30\%, yielding 8,323 examples for subsequent training.
We continue SFT from the cold-start checkpoint on these selected examples for 300 iterations.
The SFT baseline starts from the same cold-start checkpoint and trains on randomly sampled trajectories from the same teacher sets for the same number of iterations.
Other data selection strategies are discussed in our ablation studies.

At inference time, EvoSight answers visual reasoning questions with access to a stateful Python sandbox (based on SWE-Vision).
The self-verification harness reviews the initial trajectory with up to five perception and evidence checks in total across at most two rounds, with checks within each round performed in parallel, followed by at most one integrated feedback intervention.
EvoSight does not receive reference answers or correctness labels during either solution generation or self-verification.
We report accuracy averaged over three evaluation seeds.

\paragraph{Evaluation Benchmarks.}
We evaluate visual perception and reasoning on four complementary benchmarks, covering fine-grained visual understanding, perceptual accuracy, and mathematical problem solving.
BabyVision~\cite{chen2026babyvision} contains 388 questions for fine-grained visual reasoning, emphasizing visual abilities beyond linguistic knowledge.
PerceptionBench~\cite{perceptionbench2026} evaluates detailed visual perception, with individual questions targeting specific perceptual abilities.
We sample 300 questions uniformly across its subtypes and use the same subset for all compared methods.
MathVision-mini~\cite{wang2024measuring} comprises 304 questions from the test mini split and assesses mathematical reasoning from visual inputs.
Its problems originate from mathematics competitions and require models to combine image interpretation with mathematical reasoning.
ZeroBench~\cite{roberts2025zerobench} contains 100 challenging open-ended visual questions; we evaluate its main questions rather than the auxiliary subquestions.
This setting assesses complete solutions to the original problems.
We report accuracy on each benchmark and their mean value across all four.

\subsection{Main Results}
Table~\ref{tab:main_results} compares EvoSight with general MLLMs, including Qwen~\cite{qwen2026qwen36}, Gemma~\cite{gemmateam2026gemma4}, and InternVL~\cite{opengvlab2025internvl35}, as well as visual reasoning methods including ZwZ2~\cite{wei2026zoomingv2}, HopChain~\cite{wang2026hopchain}, and Beacon~\cite{wang2026beacon}.
The comparison covers configurations with and without Python tools.
We report accuracy on each benchmark and the mean value across all four benchmarks.
The SFT baseline, shown in gray, continues fine-tuning from the same cold-start checkpoint as EvoSight, using the same number of randomly sampled teacher trajectories and training iterations.
The randomly sampled trajectories come from the same teacher set used for EvoSight's preference-guided selection.
All configurations with Python use SWE-Vision for tool execution.
(1) \textbf{Overall performance.}
EvoSight achieves the highest accuracy among the compared methods on all four benchmarks, with an average of 59.2\%.
It exceeds the 48.8\% average of ZwZ2 with Python, the strongest external baseline with results on all four benchmarks, showing consistent improvements across the evaluated visual reasoning and perception tasks.
(2) \textbf{Comparison with tool-using models.}
EvoSight outperforms both general-purpose MLLMs and specialized visual reasoning methods across all four benchmarks.
It surpasses ZwZ2 on BabyVision by 17.8\% and Qwen3.6-27B on MathVision-mini by 8.1\%, the strongest external tool-using baselines on these two benchmarks, respectively.
(3) \textbf{Improvements over SFT.}
Compared with the SFT baseline continued from the same cold-start checkpoint for the same number of training iterations using randomly sampled trajectories, EvoSight improves accuracy on every benchmark, with an absolute average gain of 4.9\%.
The largest improvements occur on BabyVision and PerceptionBench, reaching 9.2\% and 5.9\%, respectively.
These results demonstrate the overall benefit of combining self-verification with learning from successful corrections.
The individual contributions of test-time verification and parameter updates are examined in the ablation study.

\subsection{Ablation Study}

% Use tighter run-in headings through the end of the visualization.
\begingroup
\makeatletter
\renewcommand{\paragraph}{\@startsection{paragraph}{4}{\z@}%
    {1.25ex plus .4ex minus .2ex}{-1em}{\normalfont\normalsize\bfseries}}
\makeatother

\begin{table}[t]
    \centering
    \caption{\textbf{Ablation study of EvoSight.}
    Mean scores over seeds on BabyVision
    and PerceptionBench$^{*}$.}
    \label{tab:ablation}
    \small
    \setlength{\tabcolsep}{3pt}
    \renewcommand{\arraystretch}{1.04}
    \begin{tabularx}{\columnwidth}{
        @{}>{\raggedright\arraybackslash}Xcc@{}
    }
        \toprule
        \textbf{Variant} &
        \textbf{BabyVision} &
        \textbf{PerceptionBench}$^{*}$ \\
        \midrule

        \rowcolor{black!4}
        \multicolumn{3}{l}{
            \textit{(a) Self-verification and training}
        } \\
        \textcolor{black!60}{\textit{SFT baseline}} &
        \textcolor{black!60}{58.6} & 
        \textcolor{black!60}{57.0} \\
        \quad w/ Self-verification & 62.1 & 60.6 \\
        \quad w/ Self-training & 64.3 & 61.2 \\
        \rowcolor{cvprblue!8}
        \rule[-3pt]{0pt}{14.5pt}\textbf{EvoSight (full)} &
        \textbf{67.8} & \textbf{62.9} \\
        \midrule

        \rowcolor{black!4}
        \multicolumn{3}{l}{
            \textit{(b) Self-verification harness}
        } \\
        Generic self-check & 62.9 & 58.5 \\
        w/o Perception Expert & 64.4 & 60.7 \\
        w/o Evidence Expert & 66.2 & 61.0 \\
        w/o Second-Round Checks & 65.6 & 60.3 \\
        \midrule

        \rowcolor{black!4}
        \multicolumn{3}{l}{
            \textit{(c) Learning from self-verification}
        } \\
        General quality checks & 59.8 & 58.1 \\
        Direct reflection on errors & 61.5 & 59.9 \\
        Relevance ratio only & 63.6 & 60.2 \\
        Correction-based preferences & 64.3 & 61.2 \\
        \bottomrule
    \end{tabularx}
\end{table}
For computational efficiency, we conduct ablation studies on BabyVision and PerceptionBench, reporting mean scores across seeds in Table~\ref{tab:ablation}.
Both benchmarks have moderate baseline accuracies, making improvements and performance drops easier to observe.

\paragraph{Self-verification and training.}
Table~\ref{tab:ablation} (a) evaluates self-verification and harness-guided training separately and in combination.
Adding the self-verification harness improves the SFT baseline on both benchmarks.
Fine-tuning on trajectories selected using the derived learning preferences yields gains of 5.7\% and 4.2\%, respectively, without test-time self-verification.
These gains show that EvoSight benefits from training guided by the harness even when self-verification is not used at inference time.
The full model further improves upon harness-guided training alone, showing that test-time verification remains useful after parameter updates.

\paragraph{Self-verification harness.}
We compare verification configurations using the same trained EvoSight checkpoint.
Generic self-check asks EvoSight to directly assess the quality of its initial trajectory without assigning separate expert roles.
The review checks whether visual interpretations are accurate, reasoning is logically consistent, and conclusions are supported by observations and tool outputs.
The full harness outperforms generic self-check by 4.9\% and 4.4\% on the two benchmarks.
Removing either the perception or evidence expert lowers performance, indicating that both visual re-examination and checks of evidential support contribute to verification.
Disabling second-round expert checks restricts verification to the initially assigned expert tasks, without additional checks based on the returned reports.
This also lowers performance, suggesting that follow-up checks help resolve remaining uncertainties.

\begin{figure*}[t]
    \centering
    \includegraphics[width=0.93\textwidth]{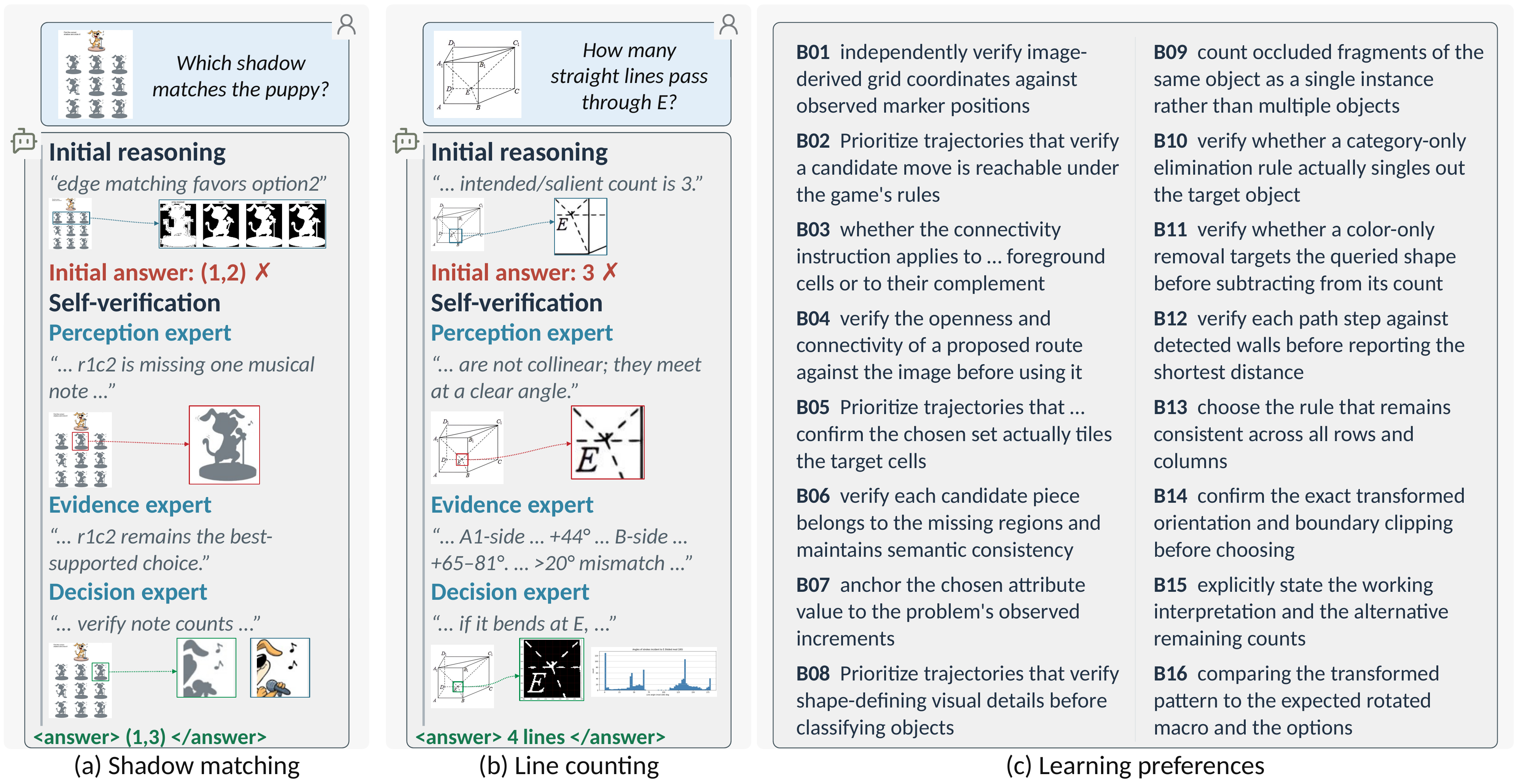}
\caption{\textbf{Raw trajectories and learning preferences.}
(a,b) The perception and evidence experts report their findings, and the decision expert provides verification feedback to guide further checks and answer revision.
(c) The 16 category-level learning preferences summarized by EvoSight from successful self-verification corrections across training tasks.}
    \label{fig:case_study}
\end{figure*}

\paragraph{Learning from self-verification.}
All learning variants are evaluated without test-time self-verification.
Selecting training trajectories using general quality ratings (logical consistency, appropriate tool use, and evidential support for conclusions) is less effective than using learning preferences derived from successful corrections.
Compared with direct reflection on initial errors, incorporating expert reports, verification feedback, and successful revisions improves performance by 2.8\% and 1.3\%.
The correction process therefore provides useful information for identifying what the model should learn.
Using only the relevance ratio for trajectory selection also lowers performance by 0.7\% and 1.0\%.
These results support combining the relevance ratio with the two largest per-preference step counts, considering both the proportion of relevant steps and the number devoted to the learning preferences.

\subsection{Visualization}
\label{sec:case_study}
\paragraph{Self-Verification Trajectories.} 
We visualize two raw trajectories in Figure~\ref{fig:case_study} to show the effectiveness of the self-verification harness and examine how expert feedback guides answer revision.
For shadow matching, the perception expert identifies a missing musical note in the initial candidate, while the evidence expert considers the initial answer supported by the recorded edge-matching results.
The decision expert therefore provides verification feedback requesting checks of note counts and boundary details.
These checks lead EvoSight to revise its answer from $(1,2)$ to $(1,3)$, illustrating how the harness handles conflicting expert reports through targeted verification.
For line counting, verifier feedback challenges the initial assumption that two diagonal arms form a single straight line.
The reported angular discrepancy exceeds $20^\circ$, prompting EvoSight to recheck the junction and revise the count from three to four.
These trajectories expose both disagreement between visual observations and matching scores, and geometric assumptions that require further verification.

\paragraph{Learning Preferences.}
We present the 16 category-level learning preferences summarized by EvoSight in Figure~\ref{fig:case_study}(c).
EvoSight's preferences include checking grid coordinates, validating candidate configurations, resolving occluded object counts, and verifying geometric transformations.
These preferences cover both visual perception and reasoning, reflecting the diversity of learning needs.
%The preferences specify concrete checks that can be identified in a trajectory.
%
These category-level preferences provide criteria for assessing reasoning steps and tool calls in teacher trajectories, connecting the weaknesses identified through self-verification to data selection for continued fine-tuning.

\par
\endgroup
\Needspace{14\baselineskip}
\section{Conclusion}
We present EvoSight, a visual agent that learns from self-verification.
Its harness coordinates perceptual and evidence checks within the same model, providing feedback to guide evidence gathering and solution revision.
EvoSight analyzes expert reports and verification feedback from successful corrections to identify weaknesses and derive learning preferences.
It then judges teacher trajectories and selects aligned examples for continued fine-tuning.
Across four visual reasoning benchmarks, combining self-verification with harness-guided training improves average accuracy over the SFT baseline by an absolute 4.9\%.
Gains without test-time self-verification further support the effectiveness of harness-guided training.

\section*{LLM Usage Statement}
We used ChatGPT and OpenAI Codex to assist with polishing the grammar and improving the language of the manuscript, as well as preparing several LaTeX tables based on our experimental results. The authors take full responsibility for the final manuscript.
{
    \small
    \linespread{0.95}\selectfont
    \setlength{\bibsep}{0pt}
    \bibliographystyle{ieeenat_fullname}
    \bibliography{main}
}


\end{document}